\documentclass[10pt,twocolumn,letterpaper]{article}

\usepackage[pagenumbers]{wacv} 
\usepackage[accsupp]{axessibility}

\usepackage{microtype}
\usepackage{tabularx}
\usepackage{makecell}
\usepackage{placeins}
\usepackage{url}

\definecolor{wacvblue}{rgb}{0.21,0.49,0.74}
\usepackage[pagebackref,breaklinks,colorlinks,allcolors=wacvblue]{hyperref}

\def\wacvPaperID{3069} 
\def\confName{WACV}
\def\confYear{2027}

\title{SemanticStress: A Dose-Controlled Benchmark for Visual--Semantic Grounding}

\author{Haoran Zhao \quad Biao Xiang \quad Sehyuk Park \quad Eduard Hovy \quad Caren Han\thanks{Corresponding author.}\\
The University of Melbourne\\
Melbourne, VIC, Australia\\
{\tt\small \{haoran.zhao.2,biao.xiang,sehyuk.park\}@student.unimelb.edu.au}\\
{\tt\small \{eduard.hovy,caren.han\}@unimelb.edu.au}
}
\begin{document}
\maketitle

\begin{abstract}
Binary image--caption benchmarks reduce each item to one hard-negative decision. We introduce \textbf{SemanticStress} to measure how model decisions change as semantic contradiction accumulates. Its 446 noise-reduced ladders each fix one image and six grounded atomic facts, then construct four captions that contradict exactly 0, 2, 4, or 6 facts while keeping that inventory fixed. Dose therefore specifies the controlled amount of semantic contradiction, not an equal-interval human-difficulty scale. The ladders span object identity, attribute binding, relations, and compositional binding, and were retained from 465 candidates through full-coverage joint consensus review by a five-person panel. We exhaustively evaluate 5,352 counterbalanced ordered caption comparisons per model, separately measuring adjacent-dose sensitivity, endpoint detection, reversal consistency, and strict-chain recovery. Across six generative vision--language models, endpoint accuracy substantially overstates graded sensitivity: the strongest model reaches 95.9\% preserve--high accuracy, compared with 77.5\% item-weighted and 76.6\% factor-macro adjacent accuracy. Under separate label-preserving donor-image controls, Qwen's aligned-minus-control contrast grows from 20.2 points at dose gap 2 to 28.0 points at gap 6; CLIP and SigLIP2 show no supported advantage, while BLIP exhibits factor-specific gains under its score-based protocol. SemanticStress exposes graded semantic dose--response across models and factors beyond single positive--negative comparisons. Benchmark metadata, evaluation code, and a reproducibility manual are available on \href{https://github.com/HaoranZhao2000/SemanticStress}{https://github.com/HaoranZhao2000/SemanticStress} without redistributing upstream image bytes.

\end{abstract}

\section{Introduction}

Fine-grained vision--language evaluation commonly asks whether an image matches a positive caption better than one carefully constructed negative. Winoground~\cite{thrush2022winoground}, ARO~\cite{yuksekgonul2023when}, SugarCrepe~\cite{hsieh2023sugarcrepe}, and related benchmarks have exposed substantial failures that aggregate retrieval and VQA scores conceal. Yet a single binary endpoint leaves a basic diagnostic question unanswered: does a model respond smoothly and systematically when the same caption becomes increasingly inconsistent with the image, or does it only distinguish an obviously corrupted endpoint?

This distinction matters for both benchmark validity and model comparison. A model may achieve high preserve--high accuracy by recognizing one salient mismatch while failing on smaller increments. Conversely, a model's apparent error may reflect A/B position bias or linguistic artifacts rather than visual grounding. A benchmark intended to measure semantic severity therefore needs three properties: an explicit unit of semantic change, repeated measurements along the same controlled item, and controls that contrast aligned and donor configurations while preserving the task structure across stronger semantic interventions.

\begin{figure*}[t]
  \centering
  \includegraphics[width=\textwidth]{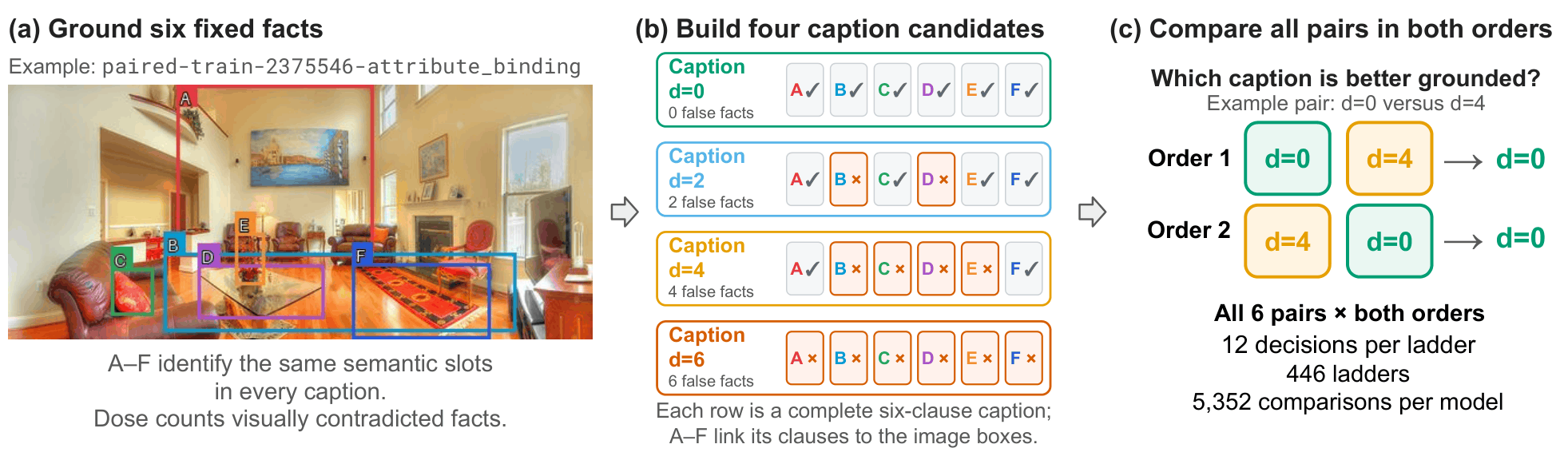}
  \caption{\textbf{SemanticStress construction and evaluation.}
  Six visually grounded atomic facts are held fixed within a ladder.
  Three disjoint swaps successively turn two additional facts from true to
  false, producing captions at doses 0, 2, 4, and 6; all six level pairs are
  evaluated in both A/B orders. Panel (c) illustrates the comparison between
  doses 0 and 4 with reversed caption positions. Across 446 ladders, this
  protocol yields 5,352 ordered comparisons per model.}
  \label{fig:teaser}
\end{figure*}

We introduce \textbf{SemanticStress}, shown in Fig.~\ref{fig:teaser}. The benchmark exhaustively evaluates all 5,352 ordered caption comparisons per model over 446 GQA/Visual Genome-grounded ladders~\cite{hudson2019gqa,krishna2017visualgenome}. Each ladder contains a fixed inventory of six atomic facts and four captions. The \emph{preserve} caption states all six facts correctly. Low, mid, and high stress instantiate the same six fact slots while contradicting exactly two, four, and six facts, respectively, through nested, factor-specific swaps. Figure~\ref{fig:worked_example} gives caption-format worked examples for all four factors. Caption length, sentence structure, and fact inventory stay fixed, so dose records the number of truth-conditional contradictions introduced.

Our evaluation compares all six pairs among the four levels and reverses caption order for each comparison. The primary metric is factor-macro accuracy on the three adjacent steps (0--2, 2--4, and 4--6), while all-pairs and preserve--high endpoint accuracy are secondary. This separates local dose sensitivity from easier endpoint discrimination. We additionally construct a label-preserving shuffled-image control: captions and the labeled-box interface remain unchanged, but the underlying visual content is replaced by a factor-matched donor. An image-grounded dose--response should be stronger with the aligned image, while this comparison does not by itself establish vision as the unique causal source.

The contribution lies in the controlled measurement protocol: fixed semantic inventories, nested contradiction doses, complete ordered comparisons, and the resulting dose--response curves. Existing GQA/Visual Genome assets provide the grounded source material.

Our contributions are:
\begin{itemize}
    \item A benchmark representation in which semantic stress is an explicit intervention \emph{dose}: the number of contradicted image-grounded atomic facts in a nested four-level ladder.
    \item A frozen, counterbalanced all-pairs protocol that separates adjacent sensitivity, endpoint detection, order consistency, and strict ladder recovery.
    \item A noise-reduced production benchmark of 5,352 counterbalanced ordered comparisons per model over 446 ladders spanning four factors, with full-coverage five-person consensus review and raw records.
    \item Evaluation of six VLMs and three score-based encoders showing model-specific factor profiles and endpoint overstatement, plus aligned-target controls for Qwen/encoders.
\end{itemize}

\section{Related Work}

\paragraph{Compositional vision--language evaluation.}
Winoground tests paired image--caption compositionality~\cite{thrush2022winoground}; ARO targets attributes, relations, and word order~\cite{yuksekgonul2023when}; SugarCrepe reduces shortcuts in compositional hard negatives~\cite{hsieh2023sugarcrepe}; and CREPE, VALSE, VL-Checklist, and SVO-Probes cover systematic compositional and linguistic phenomena~\cite{ma2023crepe,parcalabescu2022valse,zhao2022vlchecklist,hendricks2021svo}. These benchmarks establish the value of controlled negatives. SemanticStress changes the evaluation unit from a single positive--negative pair to a nested ladder whose dose increments are known and repeatedly compared within the same item.

\paragraph{Hard negatives and counterfactual grounding.}
Hard-negative mining, reweighting, and generation is widely used to improve or test fine-grained alignment~\cite{radenovic2023filtering,zhang2023contrasting,sahin2024enhancing}. HNC constructs GQA scene-graph foils over objects, attributes, and relations~\cite{donmez-etal-2023-hnc}, while COCO-Counterfactuals generates paired counterfactual images and captions for evaluation and augmentation~\cite{le2023cococounterfactuals}. CF-VLM injects counterfactual samples during fine-tuning~\cite{zhang2025cfvlm}, and SABRE constructs stress tests using generated or edited images~\cite{lan2026sabre}. More recently, SIGNPOST-Bench studies text--vision conflict through controlled scene-text interventions for geolocation~\cite{li2026signpost}. SemanticStress instead fixes one real image and semantic inventory, then accumulates nested caption-side contradictions to measure within-ladder dose curves.

\paragraph{Language priors and counterfactual stress.}
VLind-Bench isolates language-prior reliance through staged perception and counterfactual tests~\cite{lee2025vlind}; CAFE tests counterfactual attribute factuality in promptable segmentation~\cite{liang2026cafe}; CounterVQA grades video counterfactual reasoning~\cite{chen2025countervqa}; and M$^2$CQA conditions multilingual counterfactual hallucination on an initially correct answer~\cite{mousi2026once}. SemanticStress instead measures externally observable all-pairs behavior over complete nested $0/2/4/6$ ladders, including adjacent sensitivity, reversal consistency, and whole-chain recovery.

\begin{table*}[!t]
\centering
\scriptsize
\setlength{\tabcolsep}{4pt}
\begin{tabularx}{\textwidth}{@{}lXXcccc@{}}
\toprule
Benchmark & Evaluation unit & Controlled change &
\shortstack{Explicit\\dose} &
\shortstack{Nested\\levels} &
\shortstack{Prompt-order\\reversal} &
\shortstack{Donor-image\\control} \\
\midrule
Winoground~\cite{thrush2022winoground}
& Two images and two captions
& Compositional image--caption pairing
& No & No & N/A & No \\

ARO~\cite{yuksekgonul2023when}
& One image; two captions (VG), five (Order)
& Attribute, relation, or word-order perturbation
& No & No & N/A & No \\

SugarCrepe~\cite{hsieh2023sugarcrepe}
& One image with a positive and a hard negative
& Minimal object, attribute, or relation edit
& No & No & Yes$^{*}$ & No \\

\textbf{SemanticStress}
& One image with four matched captions
& Three accumulated two-fact contradictions
& \textbf{0/2/4/6} & \textbf{Yes} & \textbf{Yes} & \textbf{Yes} \\
\bottomrule
\end{tabularx}
\caption{Benchmark design comparison.
N/A: original score-based protocol.
$^{*}$SugarCrepe's official GPT-4V evaluation uses both caption orders.
Donor-image control: label-preserving replacement, tested here on Qwen and three encoders.}
\label{tab:design_compare}
\end{table*}

\paragraph{Minimal-change and invariance benchmarks.}
VisMin pairs two minimally different images with two captions and changes one object, attribute, count, or spatial relation at a time~\cite{awal2024vismin}; MiSCHiEF uses minimal image--caption pairs for safety and cultural alignment~\cite{banerjee-etal-2026-mischief}. LGIP contrasts paraphrases with rule-based semantic flips and analyzes estimated flip-strength strata~\cite{lee2025lgip}. SemanticStress fixes one real image and one six-fact inventory, constructs four nested captions with explicit contradiction counts $0/2/4/6$, evaluates all six dose pairs in both A/B orders, and measures whole-ladder response under a label-preserving visual control. The distinguishing object is therefore not merely a minimal negative, but a controlled visual semantic dose curve.

\paragraph{Broad multimodal benchmarks.}
Suites such as MME and MMBench measure broad multimodal capability~\cite{fu2023mme,liu2023mmbench}. GroundingME and FG-BMK evaluate localization and fine-grained recognition at scale~\cite{li2026groundingme,yu2026fgbmk}. CAPTURE scores detailed captions through object-, attribute-, and relation-set agreement~\cite{dong2024benchmarking}; CAPEval uses human-verified atomic checklists to separate caption coverage from precision~\cite{liu2026capeval}; and DOCCI-Critique evaluates sentence-level factuality with an explaining autorater and repair pipeline~\cite{gordon2025unblocking}. PerceptionRubrics instead calibrates instance-specific caption criteria to human perception~\cite{wei2026perceptionrubrics}. These complement our narrower repeated-measures intervention: checklist, set, or rubric scores characterize free-form outputs, whereas dose controls how much contradiction is introduced into one fixed inventory at multiple controlled levels.

Table~\ref{tab:design_compare} makes the protocol-level distinction from the closest compositional benchmarks explicit.

\section{SemanticStress Benchmark}
\label{sec:benchmark}

\subsection{Atomic facts and stress dose}

Each ladder $i$ contains one image $I_i$, six atomic facts $F_i=\{f_1,\ldots,f_6\}$, and four captions $c_{i,d}$ indexed by dose $d\in\{0,2,4,6\}$. An atomic fact is a visually checkable statement about a labeled entity, attribute, relation, or binding. Dose is defined as
\begin{equation}
  d(c,I)=\sum_{k=1}^{6}\mathbf{1}[f_k(c)\text{ contradicts }I].
\end{equation}
Semantic stress dose is a controlled intervention variable, not a model-performance metric. Precision, recall, and atomic-checklist scores such as CAPEval~\cite{liu2026capeval} characterize agreement between predictions and references, whereas dose specifies the controlled amount of semantic contradiction introduced into a fixed semantic inventory. Accuracy, reversal consistency, and strict-chain recovery are metrics measured under this intervention.
The preserve caption $c_{i,0}$ states all six facts correctly. Three disjoint swaps are then ordered and accumulated: the first produces $c_{i,2}$, the first two produce $c_{i,4}$, and all three produce $c_{i,6}$. Each step therefore adds exactly two contradicted facts while leaving length, fact inventory, and sentence template nearly fixed.

This definition is intentionally semantic rather than psycholinguistic. An ungrammatical phrase such as ``it are'' may be ambiguous or difficult to process, but it is not a SemanticStress dose unless it changes a visually grounded truth condition. Likewise, dose 6 is not defined as three times as difficult as dose 2. It is only three times the contradiction count. Behavioral difficulty is an empirical outcome reported separately by factor and model.

\subsection{Four factors}

We build candidates from GQA v1.1 scene-graph objects and attributes over Visual Genome images, with spatial predicates derived from the associated box geometry~\cite{hudson2019gqa,krishna2017visualgenome}. Lettered colored boxes are rendered on the image so every textual reference has an explicit visual referent.

\begin{table}[t]
\centering
\footnotesize
\setlength{\tabcolsep}{3pt}
\begin{tabularx}{\columnwidth}{@{}lrrX@{}}
\toprule
Factor & Cand. & Kept & Controlled operation \\
\midrule
Object & 127 & 124 & Entity names across boxes \\
Attribute binding & 125 & 118 & Attributes across entities \\
Compositional & 88 & 82 & Participants in bindings \\
Relation & 125 & 122 & Grounded spatial predicates \\
\midrule
Total & 465 & 446 & Three nested two-fact swaps \\
\bottomrule
\end{tabularx}
\caption{Benchmark composition. The retained set contains 124 object, 118 attribute-binding, 82 compositional, and 122 relation ladders.}
\label{tab:data}
\end{table}

\textbf{Object} stress permutes object identities among six labeled boxes. \textbf{Attribute binding} preserves the entity set and attribute vocabulary but swaps which entity carries which attribute. \textbf{Relation} stress reverses spatial predicates between explicitly boxed referents. \textbf{Compositional} stress preserves entities and predicates while changing participant--argument bindings, such as which person wears which item. These factors share the same dose count but are not assumed equally difficult; factor-macro reporting prevents the larger strata from dominating the primary score.

\begin{figure*}[t]
  \centering
  \includegraphics[width=\textwidth]{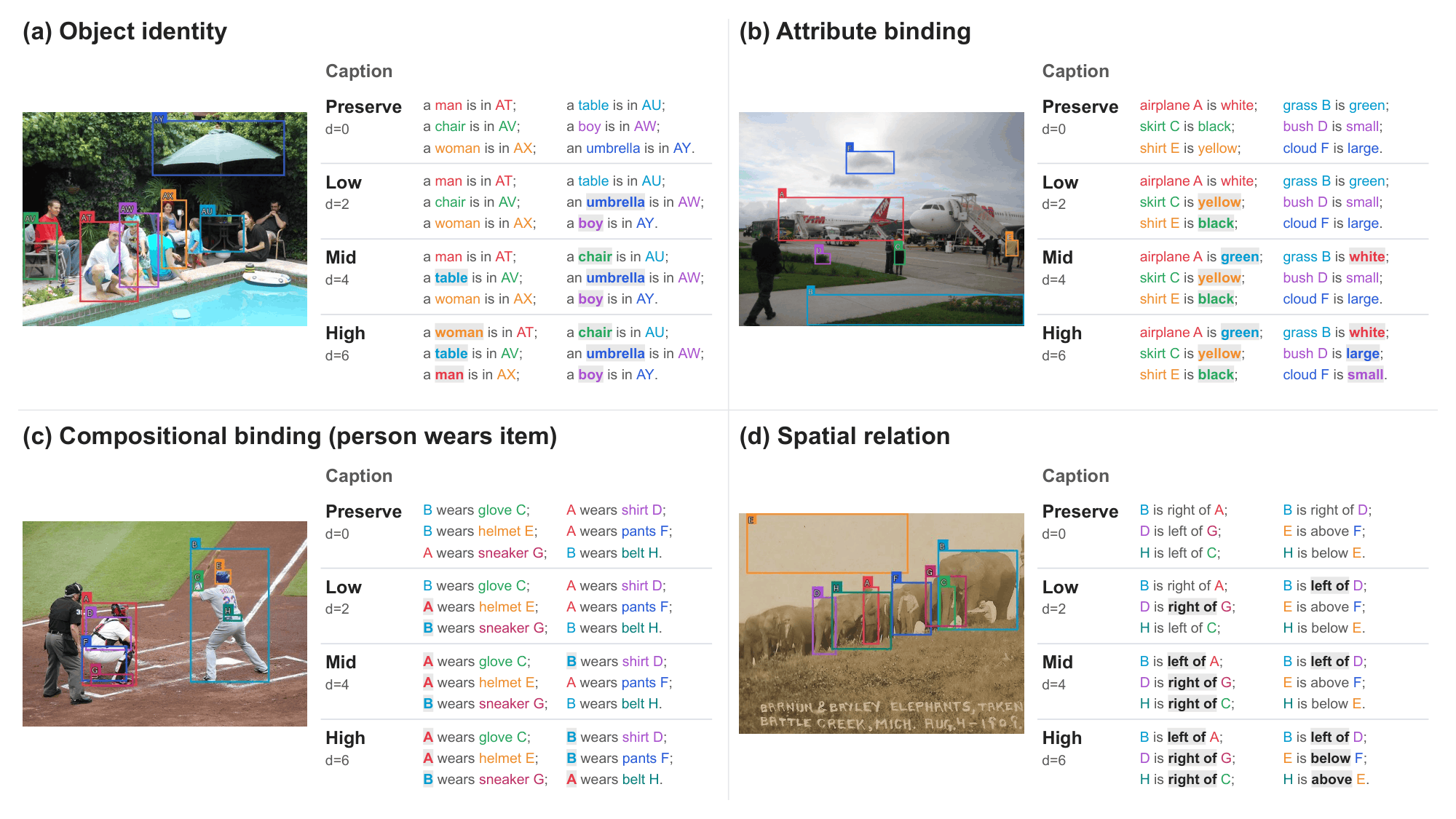}
  \caption{\textbf{Caption-format worked examples for all four semantic-stress factors.} Each panel keeps one grounded image and six fact slots fixed across preserve, low, mid, and high captions. One disjoint fact pair is accumulated per step, making exactly 0, 2, 4, and 6 clauses false while preserving caption structure and fact count. Box colors identify grounded referents and the source of moved semantic values; function words and unchanged predicates remain neutral. Bold tokens with a light-gray background mark the accumulated swapped objects, attributes, or participants, and the inverted predicates in relation ladders. Colors therefore encode grounding identity rather than truth or difficulty.}
  \label{fig:worked_example}
\end{figure*}

\subsection{Candidate validation}

Upstream scene graphs are useful but not error-free, and a formally swapped fact can remain visually plausible. We therefore treat source annotations as candidate generators rather than unquestioned ground truth. A five-person panel jointly inspected every one of 465 candidates using five binary criteria: (1) source grounding and box validity; (2--4) whether each successive swap contributes exactly two unambiguous contradictions; and (5) absence of unintended construction artifacts. Discussion produced one group-level five-field record, final decision, and notes per item; these are consensus fields, not independent per-person labels. This procedure was designed to prioritize semantic validity over benchmark yield.

The panel retained 446 ladders (95.91\%) and excluded 19. Retention was 97.64\% for object, 94.40\% for attribute binding, 93.18\% for compositional, and 97.60\% for relation. Sixteen candidates failed source grounding, four failed the low increment, two failed the mid increment, one failed the high increment, and one contained an artifact; failures may overlap. Because only post-discussion consensus decisions were recorded, we report full item coverage and retention, \emph{not} inter-rater agreement or $\kappa$. The supplementary archive contains the 465 item-level records, retained and excluded manifests, reason codes, and a reproduction script. Together, these materials make every inclusion and exclusion decision directly auditable.

\begin{figure}[t]
  \centering
  \includegraphics[width=0.96\linewidth]{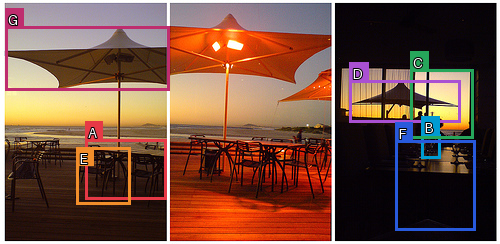}
  \caption{A rejected cross-panel relation candidate. The source is a composite of separate patio photographs, yet the proposed preserve caption compares entities across panels---for example, the glass in box B with the table in box A. Their pixel ordering does not define a grounded spatial relation within one scene, so the panel rejected the entire ladder before evaluation.}
  \label{fig:rejected}
\end{figure}

\subsection{Release and scope}

The release is pointer based: it contains image identifiers, box geometry, captions, doses, factor labels, review records, hydration code, and evaluation scripts, but no upstream image bytes. Users obtain GQA/Visual Genome assets under their original terms. Production materialization resolved all 465 candidate pointers; the included report records zero failures. The materializer logs failures, and model runners stop on missing files instead of shrinking the evaluation set. Future upstream availability remains outside our control. The anonymous artifact includes the frozen manifest, prompts, raw responses, parsed choices, model outputs, and analysis code. SemanticStress targets English natural-image grounding with boxed referents; it does not measure OCR, external knowledge, long-form generation, cultural coverage, or deployment safety.

\section{Evaluation Protocol}
\label{sec:protocol}

\subsection{Counterbalanced all-pairs evaluation}

For a pair of doses $d_a<d_b$, a model sees $I_i$ and captions $c_{i,d_a},c_{i,d_b}$ and chooses the more visually accurate caption. We issue the same request twice, once with the lower-dose caption as A and once as B. If $z_{i,p,o}\in\{0,1\}$ is correctness for ladder $i$, dose pair $p$, and order $o$, counterbalanced pair accuracy is
\begin{equation}
  A_{i,p}=\tfrac{1}{2}\left(z_{i,p,AB}+z_{i,p,BA}\right).
\end{equation}
The frozen instruction is: ``The image contains lettered boxes referenced by both candidate descriptions. Choose the one description that is more visually accurate. Compare all stated facts against the image and judge factual consistency, not writing style. Even if both descriptions contain some errors, choose the one that matches the image better. Return only A or B; do not explain.'' Captions A and B follow verbatim. Open checkpoints use non-sampling decoding; the API request specifies temperature 0 and 8--16 output tokens by model. Family-specific image preprocessing is frozen throughout all benchmark runs. For aligned runs, a strict parser accepts only A/B, retries once after an invalid response, and scores no invalid attempt; the supplement documents the control-only abstention rule. Exact processor settings and recovery rules appear there as well.

We report four complementary views. \textbf{Adjacent accuracy} averages the 0--2, 2--4, and 4--6 pairs and is the primary graded measure. \textbf{All-pairs accuracy} averages all six pairs. \textbf{Endpoint accuracy} uses only 0--6 and corresponds to a conventional binary benchmark. \textbf{Endpoint overstatement} is endpoint minus adjacent accuracy. Our primary aggregate first averages adjacent accuracy within each factor and then equally across the four factors.

\textbf{Reversal consistency} is the fraction of adjacent comparisons whose mapped semantic decision is unchanged after A/B reversal, regardless of correctness. \textbf{Strict chain} requires all three adjacent comparisons to be correct in both orders for a ladder. These criteria prevent a model with a strong position preference from receiving an apparently informative score merely because positions are balanced in aggregate. Strict recovery therefore conjuncts six binary decisions; fair independent guessing yields $1/64=1.56\%$.

\subsection{Visual-dependence control}

Textual regularities can remain even when two captions have identical templates. We therefore evaluate Qwen3-VL-8B and all three encoders under a \emph{label-preserving shuffled-image} control. Within each factor, a deterministic derangement (seed 27; no fixed points) assigns every target ladder a different donor ladder. The donor supplies only the underlying raw image; the target's captions, dose labels, normalized box geometry, labels, colors, and evaluation protocol are retained, and its boxes are re-rendered on the donor image. Thus, ``factor-matched'' means same-factor only: donor object inventory, box occupancy, and scene complexity are not matched. The paired aligned-minus-control contrast compares the same target ladders. Unlike a blank image, this control preserves the labeled-box interface and avoids the missing-label shortcut caused by swapping finished overlays. However, it intentionally breaks the target box--caption relationship and can create an unnatural overlay--caption configuration. The delta is therefore an operational aligned-target contrast, not an isolated causal estimate of visual reasoning. Removing boxes would leave the captions' lettered referents undefined and would not be a task-preserving ablation.

\subsection{Models and statistics}

We evaluate Qwen3-VL-8B~\cite{qwen3vl}, InternVL3-8B~\cite{internvl3}, LLaVA-OneVision-7B~\cite{li2024llavaonevision}, Gemma-3-12B-IT~\cite{gemma3}, SmolVLM2-2.2B~\cite{smolvlm2}, and GPT-5.4~\cite{openai_gpt54}. For the proprietary reference, we requested the official OpenAI API model ID \texttt{gpt-5.4} on 3 August 2026; it is not an assumed upper bound. Each VLM receives 12 requests per ladder (six pairs by two orders), for 5,352 valid scored requests per model; the primary adjacent-only metric needs 2,676. We also induce pairwise choices from image--caption scores for CLIP ViT-L/14~\cite{radford2021learning}, SigLIP2 Base/16@224~\cite{tschannen2025siglip2}, and BLIP ITM Base COCO~\cite{li2022blip}; these checkpoints span contrastive similarity and image--text-matching scoring families. Encoders neither receive the forced-choice instruction nor generate A/B responses, and order metrics do not apply; their results are complementary checkpoint diagnostics, not a homogeneous leaderboard or directly comparable effect sizes. Ties receive half credit. Hardware and measured request-time totals appear in the supplement.

All model configurations and raw responses are frozen in the release. Open-checkpoint inference can be rerun from those configurations. For GPT-5.4, stored timestamped responses make parsing and analysis exactly reproducible, but future API calls are not guaranteed to reproduce provider behavior or outputs. Confidence intervals use 5,000 ladder-level bootstrap samples, stratified by factor; control intervals pair aligned and control outcomes from the same ladders.

\section{Results}
\label{sec:results}

\begin{table*}[t]
\centering
\small
\begin{tabular}{@{}lcccccc@{}}
\toprule
Model & \shortstack{Factor-macro\\adjacent} & \shortstack{Item-weighted\\adjacent} & \shortstack{Item-weighted\\endpoint} & \shortstack{Endpoint\\overstatement} & \shortstack{Reversal\\consistency} & \shortstack{Strict-chain\\recovery} \\
\midrule
Qwen3-VL-8B & 76.6 [75.2, 78.0] & 77.5 & 95.9 [94.5, 97.1] & 18.3 [16.8, 19.9] & 57.6 & 20.2 \\
InternVL3-8B & 74.6 [73.3, 75.9] & 76.3 & 89.3 [87.4, 91.3] & 13.1 [11.5, 14.8] & 57.5 & 24.7 \\
LLaVA-OneVision-7B & 71.9 [70.4, 73.5] & 72.0 & 85.8 [83.5, 87.9] & 13.8 [11.9, 15.6] & 52.5 & 12.3 \\
Gemma-3-12B-IT & 69.7 [68.3, 71.1] & 69.7 & 89.2 [87.1, 91.3] & 19.5 [17.2, 21.6] & 45.9 & 10.1 \\
GPT-5.4 & 60.7 [59.1, 62.2] & 61.1 & 69.6 [66.8, 72.3] & 8.5 [5.9, 11.0] & 39.4 & 6.3 \\
SmolVLM2-2B & 50.5 [50.1, 50.8] & 50.5 & 51.3 [50.4, 52.4] & 0.8 [0.0, 1.6] & 2.1 & 0.0 \\
\bottomrule
\end{tabular}
\caption{Results on 446 ladders (\%). Factor-macro adjacent accuracy is primary; the remaining metric columns are item-weighted over ladders. Brackets show 95\% ladder-bootstrap intervals where reported. Reversal consistency and strict-chain recovery are defined in Sec.~\ref{sec:protocol}.}
\label{tab:main_results}
\end{table*}

\subsection{Binary endpoints overstate graded sensitivity}

Table~\ref{tab:main_results} shows a large separation between the binary endpoint and adjacent-dose performance. Qwen3-VL-8B obtains the strongest factor-macro adjacent score, 76.6\% [75.2, 78.0], while its item-weighted endpoint is 95.9\% [94.5, 97.1]. Its item-weighted endpoint overstatement is 18.3 points [16.8, 19.9]; Gemma's is 19.5 points, and InternVL and LLaVA remain at 13.1--13.8 points. SmolVLM2 is the exception because it remains near chance throughout. A single preserve--high comparison would therefore make several models appear close to saturation while hiding substantial difficulty in distinguishing consecutive stress doses.

This masking follows from the comparison geometry: the endpoint accumulates all three swaps and offers six contradictory facts as possible evidence, whereas an adjacent decision isolates only the next two-fact increment. A model can therefore succeed once mismatches are abundant while remaining unreliable on the local steps that define graded sensitivity along the semantic ladder.

The strict-chain metric is more demanding still. No model reconstructs more than 24.7\% of ladders with all three adjacent relations correct in both orders. InternVL has the highest strict-chain rate despite ranking second on the primary metric, illustrating that aggregate pair accuracy and whole-ladder reliability measure different behavior. For the five non-chance VLMs, observed strict recovery (6.3--24.7\%) is at or above a descriptive independence reference formed by multiplying the three transition-wise both-order success rates (2.9--17.0\%). Thus the low absolute values are compatible with conjunctive compounding plus ladder heterogeneity, rather than by themselves demonstrating additional cross-transition inconsistency; the complete reference table is in the supplement. Across those five VLMs, correct-in-both-orders rates decrease from 51.3\% on preserve--low to 46.8\% on low--mid and 41.7\% on mid--high. Averaged over the same models, descriptive 0--2/2--4/4--6 accuracies are 81.8/80.3/79.9 for attribute, 68.0/61.0/58.3 compositional, 69.9/67.5/65.9 object, and 74.3/72.7/68.6 relation; ladder-bootstrap intervals appear in the supplement.

Counterbalancing is also necessary because position preferences vary sharply across models: raw A-choice rates range from 1.5\% to 62.8\%. This spread motivates evaluating both A/B orders and should be interpreted as sensitivity to the forced-choice interface rather than an architectural effect.

\subsection{Stress factors expose distinct model profiles}

\begin{figure}[t]
  \centering
  \includegraphics[width=\linewidth]{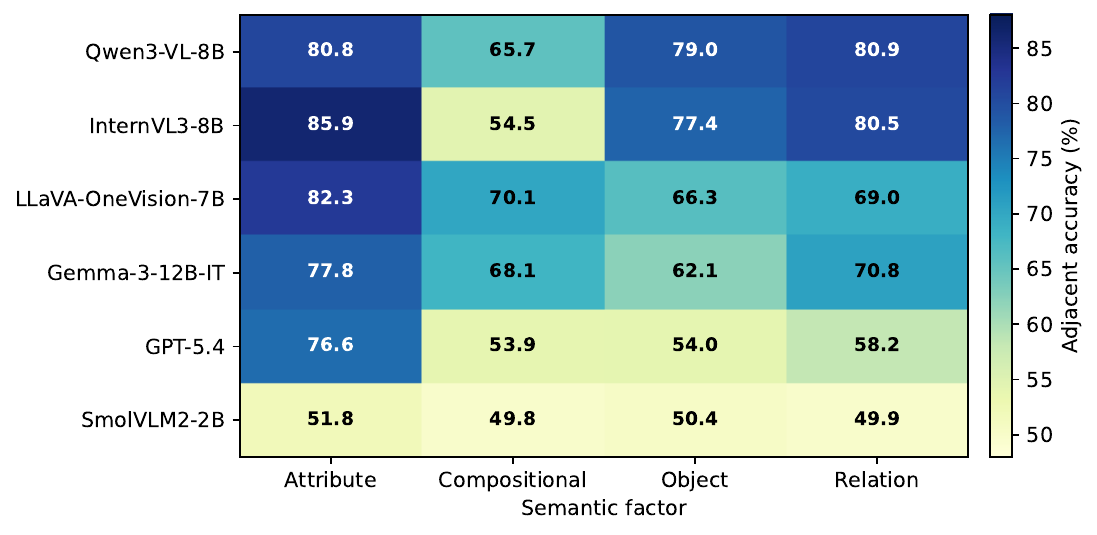}
  \caption{Factor-stratified adjacent counterbalanced accuracy. Columns contain attribute binding $n=118$, compositional $n=82$, object $n=124$, and relation $n=122$ ladders. The weakest factor depends on the model; cell-wise 95\% bootstrap intervals are reported in the supplement. Cells report exact percentages.}
  \label{fig:factor}
\end{figure}

Figure~\ref{fig:factor} shows heterogeneous factor profiles. InternVL is strongest on attribute binding (85.9\% [83.2, 88.6]) but falls to 54.5\% [52.4, 56.7] on compositional binding. Qwen is more even, with 79.0--80.9\% on object, attribute, and relation but 65.7\% [62.2, 69.3] on compositional ladders. Descriptively, LLaVA is comparatively strong on compositional binding (70.1\%) and weak on object identity (66.3\%), while Gemma shows a similar pattern (68.1\% versus 62.1\%); GPT-5.4 reaches 76.6\% on attributes but 53.9--58.2\% elsewhere. These differences argue for reporting factor strata rather than treating dose count as a universal cross-factor difficulty scale.

Compositional binding is nevertheless the hardest factor on average across the six VLMs (60.4\% mean adjacent accuracy). Unlike an object or attribute swap, it preserves the visible entities and lexical predicates while changing which participant owns or wears each boxed item. Success therefore requires resolving several referents and their role bindings jointly; a salient noun or color mismatch is insufficient. On the ladder in Fig.~\ref{fig:worked_example}(c), three models choose B for all 12 ordered comparisons, InternVL chooses A for all 12, and Gemma chooses B in 11; only LLaVA is correct in both orders on five of the six semantic pairs. Across all 82 compositional ladders, mean pairwise box IoU has little monotonic association with six-model mean adjacent accuracy ($\rho=0.08$); the lowest- and highest-overlap quartiles score 59.9\% and 61.2\%. This check does not reveal an overlap trend that explains the factor-wide gap; complete choices and geometry checks are given in the supplement.

\subsection{Models exhibit graded dose--response}

\begin{figure*}[t]
  \centering
  \includegraphics[width=\textwidth]{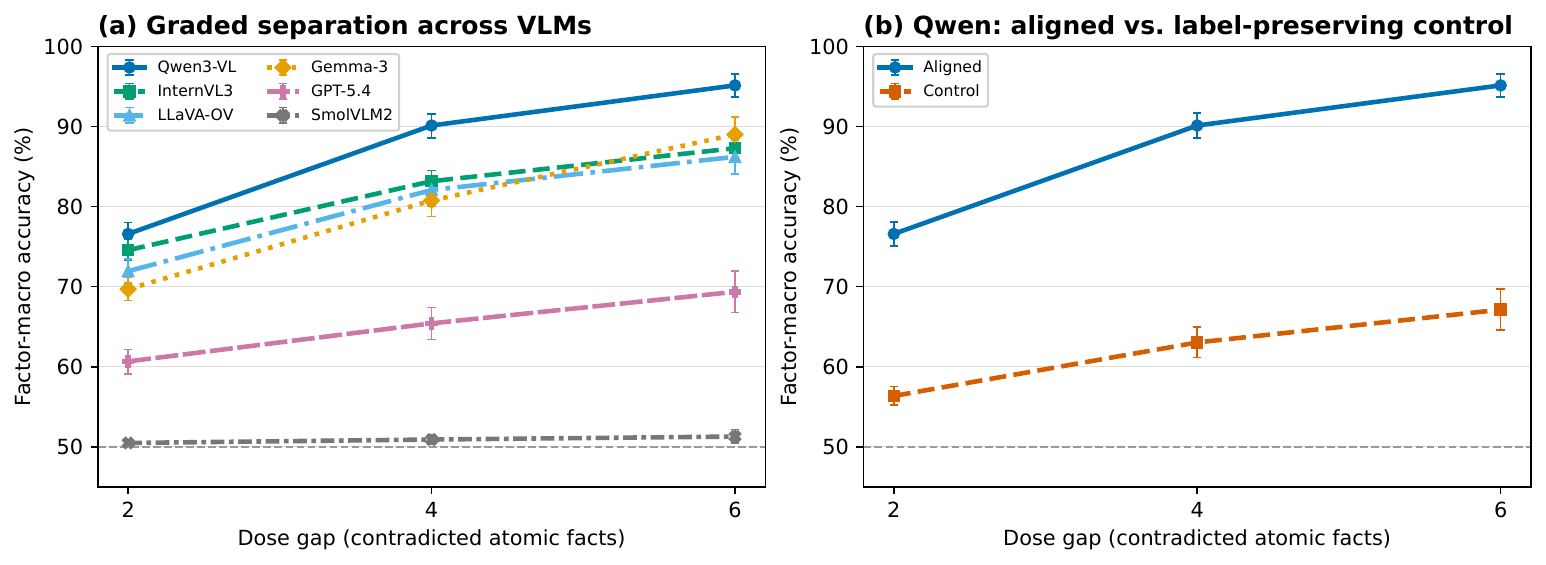}
  \caption{\textbf{Dose separation across contradiction gaps.} (a) Factor-macro accuracy as captions differ by 2, 4, or 6 contradicted atomic facts; five VLMs improve with gap, while SmolVLM2 remains near chance. (b) Qwen on aligned images and the label-preserving donor-image control defined in Sec.~\ref{sec:protocol}. All points are factor-macro averages, and error bars show 95\% factor-stratified ladder-bootstrap intervals. Table~\ref{tab:main_results} reports the item-weighted endpoint, which differs slightly because factor sizes are unequal.}
  \label{fig:dose}
\end{figure*}

Figure~\ref{fig:dose}(a) plots accuracy against the number of contradicted facts separating two captions. Qwen rises from 76.6\% at gap 2 to 90.1\% at gap 4 and 95.1\% at gap 6. Figure~\ref{fig:dose} uses factor-macro aggregation at every gap, whereas Table~\ref{tab:main_results}'s secondary endpoint is item weighted; unequal factor sizes explain the corresponding 95.1\% versus 95.9\% values. The other capable VLMs also improve with gap, but with different slopes and ceilings. This is the central signal enabled by the ladder design: the benchmark measures not only whether a model detects stress, but how separation changes as semantic evidence accumulates.

\subsection{Qwen shows a large aligned-target contrast}

Under Qwen's label-preserving control, factor-macro accuracy is 56.3\%, 63.0\%, and 67.1\% at gaps 2, 4, and 6, compared with 76.6\%, 90.1\%, and 95.1\% when aligned. The paired aligned-minus-control contrasts are therefore 20.2, 27.1, and 28.0 points, each with a 95\% interval entirely above zero. More importantly, the aligned curve's gap-2-to-gap-6 span exceeds the control span by 7.8 points [4.9, 10.6]. This pattern is consistent with aligned target content contributing to the response rather than merely adding a constant offset, although it does not rule out caption regularities, pretrained priors, or donor-interface artifacts. Most separation occurs from gap 2 to 4; the additional contrast from gap 4 to 6 is not supported, indicating saturation.

The control is nevertheless above chance, especially at larger gaps. This residual may reflect caption regularities, pretrained language priors, or their interaction with the preserved box interface; the present control cannot identify their contributions. A caption-only input would not preserve the task because the captions' box letters would lose visual referents. Accordingly, our claim is that Qwen's response changes substantially when the aligned target is replaced by a donor, not that every VLM is equally image grounded or that vision is uniquely causal. Complementary controls should permute labels within one image and match donors on object inventory, box occupancy, and scene complexity.

A ladder-disjoint supervised caption-only probe (five factor-stratified folds; train-fold word 1--3-gram TF--IDF; antisymmetric both-order features) reaches 53.9\% factor-macro adjacent accuracy [52.0, 55.8]. Relation is 60.4\% and the other factors are at most 53.5\%; masking box identifiers leaves 54.0\%, while surface statistics score 50.0\%. Thus modest lexical relation plausibility remains, but this in-distribution diagnostic is neither a task-preserving baseline nor directly comparable to zero-shot VLMs; full details are in the supplement.

\begin{table}[t]
\centering
\scriptsize
\setlength{\tabcolsep}{3pt}
\begin{tabular}{lrrrrr}
\toprule
Encoder & \shortstack{Aligned\\adjacent} & \shortstack{Aligned\\all-pairs} & \shortstack{Aligned\\endpoint} & \shortstack{Control\\all-pairs} & \shortstack{Aligned--control\\$\Delta$ [95\% CI]} \\
\midrule
CLIP-L/14 & 49.1 & 48.1 & 47.2 & 48.9 & -0.8 [-3.3, 1.6] \\
SigLIP2-B/16 & 51.5 & 51.6 & 51.8 & 51.2 & 0.4 [-2.5, 3.3] \\
BLIP-ITM-B & 56.2 & 58.1 & 61.3 & 47.5 & \textbf{10.6 [7.4, 13.8]} \\
\bottomrule
\end{tabular}
\caption{Score-based encoder factor-macro accuracy (\%), with pairwise choices induced from image--caption scores. Aligned columns use target images; control uses label-preserving donors. $\Delta$ is the paired aligned-minus-control difference with a 95\% ladder-bootstrap interval; bold indicates support above zero.}
\label{tab:encoder_results}
\end{table}

Table~\ref{tab:encoder_results} further separates encoder families. CLIP and SigLIP2 remain near chance with no supported aligned--control contrast. BLIP reaches 58.1\% all-pairs factor-macro accuracy and has a 10.6-point contrast [7.4, 13.8], supported for attributes and relations but not objects or compositional binding. BLIP alone uses a cross-modal image--text-matching scorer, but training data, objectives, capacity, resolution, and preprocessing also differ; this checkpoint contrast cannot attribute the difference to architecture.

\section{Discussion and Limitations}

\paragraph{How to read the benchmark.}
SemanticStress is a multi-view diagnostic. Factor-macro adjacent accuracy is primary, while endpoint accuracy, reversal consistency, and strict-chain recovery capture coarse discrimination, order stability, and complete ladder recovery. Because strict-chain recovery conjoins six ordered decisions, a low value need not imply inconsistency beyond accumulated pairwise errors. We recommend reporting all metrics alongside per-factor scores.

\paragraph{From hard negatives to dose curves.}
Within each ladder, the image, six grounded fact slots, caption length, and template remain fixed while three disjoint swaps accumulate; each step changes exactly two truth values in the same inventory. Complete within-ladder comparisons therefore measure how discrimination changes with controlled contradiction gap, while endpoint, adjacent, reversal, and strict-chain views separate coarse detection from local and order-stable sensitivity. Dose is an intervention count, not an equal-interval difficulty claim: equal counts can differ across factors and items.

\paragraph{Controls and protocol comparability.}
The donor-image control preserves captions, dose labels, box labels, colors, and normalized geometry while replacing the aligned target with a different donor selected within the same factor. All dose comparisons within a ladder reuse the identical boxed image and label inventory, so the overlay is a fixed interface condition rather than a dose-varying manipulation; it may nevertheless depress absolute performance and limit transfer to box-free grounding. Because the resulting scene may be unnatural for the retained captions, aligned-minus-control measures sensitivity to target replacement under this interface, not a vision-only causal effect. Stronger controls could match donors more tightly on object inventory, occupancy, and scene complexity. Prompted VLM and score-induced encoder choices likewise support within-protocol dose profiles, not one homogeneous leaderboard.

\paragraph{Human validity and remaining uncertainty.}
All candidates underwent five-person discussion, but retained records store the resulting consensus rather than five independent judgments. They document full-coverage filtering and exclusions, not inter-rater reliability or human performance; the 95.91\% retention rate is curation yield, not human accuracy. Edge cases may remain contestable. We therefore call the benchmark \emph{noise reduced} and leave blinded individual agreement and human dose sensitivity to future work.

\paragraph{Access, compute, and intended use.}
The pointer-based release leaves source images under their original GQA/Visual Genome terms. Production resolved all 465 candidates; the materializer logs failures, and runners stop on missing assets, although upstream availability remains outside our control. Full all-pairs evaluation uses 5,352 valid requests per model, while adjacent-only scoring uses 2,676. The 446 ladders are intended as a curated diagnostic evaluation set, not a training corpus, and uncertainty is estimated by factor-stratified, ladder-level bootstrap rather than treating the 5,352 requests as independent samples. The benchmark covers English boxed-reference captions over natural images and does not support claims about open-ended generation, cultural coverage, identity, fairness, safety, or deployment readiness.

\section{Conclusion}

SemanticStress turns contradiction count into a nested $0/2/4/6$ intervention over one image and a fixed six-fact inventory under a frozen, counterbalanced all-pairs protocol. Across 446 ladders, six VLMs, and three score-based encoders, binary endpoints overstate adjacent sensitivity, reversal exposes position bias, and factor profiles reveal unequal difficulty, especially for compositional binding. Intermediate comparisons expose grounding weaknesses that endpoint accuracy can conceal. Together, these measurements characterize how grounding sensitivity varies across contradiction levels and semantic factors. Aligned-target controls quantify response changes under image replacement without attributing them uniquely to vision. Released ladders, captions, bounding boxes, source-image references, and image-preparation scripts support further graded-grounding evaluation.

\section*{Acknowledgments}
This research was supported by 
the Institute of Information \& communications Technology Planning \& Evaluation (IITP) grant funded by the Korea government(MSIT) (No.RS-2025-02217259, Development of self-evolving AI bias detection-correction-explain platform based on international multidisciplinary governance), (No.RS-2026-25519206, Development of human-like intelligent generative agents based on interactive multimodal reverse prompting), (RS2024-00395401, Development of VFX creation and combination using generative AI)
and the Korea Planning \& Evaluation Institute of Industrial Technology (KEIT) funded by the Ministry of Trade, Industry and Energy (No.RS-202525458052, Development of Core Technologies for Manufacturing Foundation Models)
and funding from the Google Award for Inclusion Research Program (G222897).

{
    \small
    \bibliographystyle{ieeenat_fullname}
    \bibliography{main}
}

\end{document}